\documentclass{article}
\usepackage{iclr2027_conference,times}
\usepackage[T1]{fontenc}
\usepackage{amsmath,amssymb}
\usepackage{booktabs,tabularx,longtable}
\usepackage{graphicx}
\usepackage[hidelinks]{hyperref}
\usepackage{url}
\let\cite\citep
\newcommand{\NumTasks}{60}
\newcommand{\NumChecks}{1{,}268}
\title{GRACE-Bench: Can Coding Agents Make\\Game Systems Work Together?}
\author{%
  Weiwei Xu\textsuperscript{1,2\textasteriskcentered}\quad
  Yihua Zhu\textsuperscript{2}\quad
  Hengzhi Ye\textsuperscript{1}\quad
  Weixu Qiao\textsuperscript{2\textdagger}\quad
  Wei Wang\textsuperscript{2}\\[2pt]
  \textbf{Wenbo Li\textsuperscript{2}\quad
  Kai Gao\textsuperscript{3}\quad
  Hao Huang\textsuperscript{4}\quad
  Yuzhen Shi\textsuperscript{2}\quad
  Minghui Zhou\textsuperscript{1\textdagger}}\\[4pt]
  \textsuperscript{1}Peking University\qquad \textsuperscript{2}Alibaba Group\\
  \textsuperscript{3}University of Science and Technology Beijing\qquad \textsuperscript{4}Tsinghua University%
}
\hypersetup{
  pdftitle={GRACE-Bench: Can Coding Agents Make Game Systems Work Together?},
  pdfauthor={Weiwei Xu, Yihua Zhu, Hengzhi Ye, Weixu Qiao, Wei Wang, Wenbo Li, Kai Gao, Hao Huang, Yuzhen Shi, Minghui Zhou}
}
\iclrfinalcopy

\begin{document}
\maketitle
\begingroup
\makeatletter
\renewcommand{\@makefntext}[1]{\noindent#1}
\makeatother
\renewcommand{\thefootnote}{}
\footnotetext[0]{%
  \begin{tabular}[t]{@{}l@{}}
    \makebox[1em][l]{\textsuperscript{\textasteriskcentered}}This work was done while Weiwei Xu was an intern at Alibaba Group.\\
    \makebox[1em][l]{\textsuperscript{\textdagger}}Correspondence to Weixu Qiao
    (\href{mailto:qiaoweixu.qwx@alibaba-inc.com}{\texttt{qiaoweixu.qwx@alibaba-inc.com}})\\
    \phantom{\makebox[1em][l]{\textsuperscript{\textdagger}}}and Minghui Zhou
    (\href{mailto:zhmh@pku.edu.cn}{\texttt{zhmh@pku.edu.cn}}).
  \end{tabular}%
}
\endgroup

\begin{abstract}
\makeatletter
\renewcommand{\@makefntext}[1]{%
  \hangindent=1em\noindent\makebox[1em][l]{\@makefnmark}#1}
\makeatother
Coding agents are increasingly used to implement features and repair defects in existing software projects. Game projects make this work especially demanding: a single requirement often spans player input, physics, gameplay rules, object lifecycles, and visual feedback, so meeting it requires these systems to work together through shared runtime state and event sequences. To test whether coding agents can meet such complete game-development requirements, we introduce \mbox{GRACE-Bench}\footnote{Dataset available at \url{https://huggingface.co/datasets/skylenage-ai/GraceBench}.}: 60 extension and repair tasks in existing Godot 2D projects, with 1,268 scored executable checks organized into gate, behavior, and integration layers. The layers cover execution prerequisites, designated mechanisms, and required cross-system interactions of the same task, so each answer is judged against its complete requirement and each failure is located in a layer. Among 12 models, the best resolves 42 of 60 tasks (70.0\%). Of 325 submissions that pass every gate and behavior check, 220 pass every integration check, 103 have a measured integration failure (31.7\%; task-resampling 95\% interval 24.1--39.5\%), and two have an unresolved integration outcome. The measured failures span 39 tasks and all 12 models. After removing the ten most frequently failed integration checks, 80 submissions still have a measured integration failure. Recorded runtime evidence and targeted replay link measured failures to unmet requirements and their gameplay consequences, showing the diagnostic value of the layered checks. Because the same scored checks apply to every answer for a task, GRACE-Bench can be rerun to test whether future agents genuinely improve at meeting complete development requirements.
\end{abstract}

\section{Introduction}

Coding agents are increasingly used to implement features and repair defects in existing software projects~\cite{sweagent,swebench,swebenchpro,featurebench}. Game projects make this work especially demanding, because a single requirement often spans several systems. Games couple player input, physics, gameplay rules, object lifecycles, and visual feedback through shared state and event sequences. An item pickup may update a resource counter, remove a world object, refresh the interface, and free a quota slot for a later spawn. Correctness depends on these state changes remaining consistent and occurring in the required order. A game-development task therefore requires both the designated mechanisms and the relationships among them, and evaluating it requires checking whether these behaviors work together at runtime.

Recent benchmarks provide several approaches to evaluating game development. GameDevBench~\cite{gamedevbench} pairs tutorial-derived Godot tasks with deterministic runtime tests, while GameCraft-Bench~\cite{gamecraftbench} evaluates complete Godot games through replay and multimodal rubric judging. WorldCoder-Bench~\cite{worldcoderbench} checks runtime states and transitions through hidden contracts, and GameGen-Verifier~\cite{gamegenverifier} uses injected states and bounded interactions to verify specification keypoints. We ask: \textbf{can coding agents meet complete game-development requirements, in which several game systems must work together?} Answering this requires grading the designated mechanisms and the required interactions among them within the same implementation. An implementation whose mechanisms all pass may still fail a required interaction; without checks of these interactions it would count as complete, and tracing such failures to the specification and runtime evidence shows which requirement remains unmet.

To study this question, we introduce GRACE-Bench (Game Runtime And Capability Evaluation), a benchmark of 60 extension and repair tasks in existing Godot 2D projects spanning ten gameplay genres. Each task supplies a starter project, a development specification, and any referenced public observations. Its executable checks are organized into three layers: \emph{gate} checks test execution prerequisites and access to the tested objects; \emph{behavior} checks exercise designated mechanisms and their boundary cases; and \emph{integration} checks test the relationships among mechanisms required by the task specification, including state consistency, event ordering, and resource accounting. All three layers assess requirements of the same development task. For each submitted implementation, we retain outcomes across all three layers and quantify integration failures conditional on validly passing every gate and behavior check.

The benchmark contains 1,268 scored executable checks. Each task includes a public contract specifying how tested objects can be reached, driven, and observed. Private probes, installed after the agent finishes, execute the specified scenarios and record named runtime outcomes; deterministic assertions over those outcomes determine the check results. Reference implementations, deliberately faulty implementations, and recorded calibration outcomes support inspection of the checks and their correspondence to the specification, addressing the test-oracle problem~\cite{barr2015oracle,liu2023evalplus,yu2025utboost}. Seven diagnostic dimensions---state, lifecycle, timing, numeric, visual, physics, and the game's decision rules---group checks by the kind of requirement they assess. Per-check observations and archived agent trajectories provide evidence for examining where an implementation fails and, when the evidence supports it, why.

Our analysis covers 720 task--model outcomes from 12 models. Among 325 submitted answers that pass every gate and behavior check, 103 fail at least one integration check (31.7\%; 95\% interval 24.1--39.5\% over task resamples), 220 pass every check, and two have unresolved integration outcomes. Measured failures span 39 tasks and all 12 models. Removing the ten most frequently failed integration checks leaves 80 failing answers (24.6\%). Within the 325 answers, timing has the highest integration failure rate per valid check (53/454, 11.7\%), and lifecycle accounts for the most failed checks (76 of 228). The examples below concern placement that depends on vehicle position and movement that depends on clearing zone effects at respawn.

\begin{figure}[t]
\centering
\includegraphics[width=\linewidth]{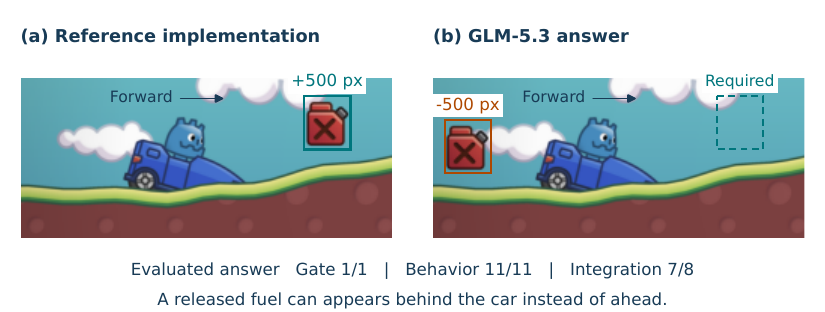}
\caption{\textbf{Behavior checks pass, but a task-required interaction fails.} Separate replays of the evaluated scenario for Task 48's reference implementation (left) and an archived GLM-5.3 answer (right). At release, the car is at $x=23{,}000$; the required can position is $23{,}500$, but the answer produces $22{,}500$. The dashed box marks the required position, not a rendered object. The layer counts come from the full evaluation; the screenshot replay checks only scene readiness and deferred-release placement.}
\label{fig:evidence}
\end{figure}

Consider a deferred spawn that must coordinate an item quota with the state of a moving vehicle (Task 48; Figure~\ref{fig:evidence}). A fuel can cannot spawn while the quota is full. Once a slot opens, the task requires it to appear at the larger of its planned position and 500 pixels ahead of the car. An archived GLM-5.3 answer implements the placement formula correctly and passes every gate and behavior check, yet a separate replay places the can 500 pixels \emph{behind} the car. This 1,000-pixel error arises because the spawner fails to retrieve the car's position and supplies zero to the formula (Section~\ref{sec:case48}). Correct placement therefore requires the spawner to apply the rule using the vehicle's current state when the slot becomes available.

This case illustrates what GRACE-Bench measures: whether the requested mechanisms work together, and which requirement fails when they do not.

\paragraph{Contributions.}
We make three contributions:
\begin{itemize}
  \item \textbf{A benchmark for complete game-development requirements.} GRACE-Bench comprises 60 extension and repair tasks in existing Godot 2D projects across ten gameplay genres, with 1,268 scored executable checks at three layers: gate checks for execution prerequisites, behavior checks for designated mechanisms, and integration checks for the cross-system interactions each task requires. Retaining outcomes in all three layers for each answer shows which layers fail; seven diagnostic dimensions classify non-gate checks (Section~\ref{sec:bench}).
  \item \textbf{Inspectable checks.} Tasks are built through a staged pipeline with separated roles and human approval gates. Reference and deliberately faulty implementations with calibration records support inspection of the checks against the specification (Section~\ref{sec:judge} and Appendix~\ref{app:construction}).
  \item \textbf{Evaluation of 12 models and failure analysis.} Of 325 submissions satisfying the gate and behavior checks, 103 still have measured integration failures across 39 tasks and all 12 models. Runtime observations and targeted replay connect selected failures to their gameplay consequences (Sections~\ref{sec:results} and~\ref{sec:breaks}).
\end{itemize}

\section{Related Work}

\paragraph{From code generation to project modification.}
HumanEval~\cite{humaneval} evaluates function synthesis with executable tests. SWE-bench and SWE-bench Pro~\cite{swebench,swebenchpro} evaluate issue resolution in existing repositories, while FeatureBench~\cite{featurebench} covers feature implementation and reconstruction. SWE-agent~\cite{sweagent} studies the agent--computer interface for these workflows. GRACE-Bench evaluates edits to existing game projects, where task completion requires specified mechanisms and their runtime interactions to hold within the same implementation.

\paragraph{Game development and runtime verification.}
GameDevBench~\cite{gamedevbench} pairs tutorial-derived Godot tasks with deterministic runtime tests, verified references, and human review. GameCraft-Bench~\cite{gamecraftbench} evaluates complete Godot games through replay and multimodal rubric judging. WebGameBench~\cite{webgamebench} retains per-requirement pass/fail/unverified evidence from browser interaction, and GameXpert-Bench~\cite{gamexpertbench} evaluates generation, repair, and optimization with runtime, integration, and regression checks. WorldCoder-Bench~\cite{worldcoderbench} verifies Three.js worlds through hidden, mutation-hardened state and transition contracts. GameGen-Verifier~\cite{gamegenverifier} uses specification keypoints, injected states, and bounded interactions, combining visual judgments with applicable programmatic assertions. GRACE-Bench retains check outcomes across its three layers and examines integration failures \emph{conditional on validly passing every gate and behavior check}. This analysis identifies additional failed checks in the same implementation and links them to the task requirements. Appendix~\ref{app:relatedprotocols} compares the evaluation objects, evidence, and units of judgment of these protocols.

\paragraph{Test adequacy and grading evidence.}
EvalPlus~\cite{liu2023evalplus} shows that additional tests expose errors missed by original code-generation benchmarks; UTBoost~\cite{yu2025utboost} examines insufficient tests and test-log parsing in SWE-bench. The test-oracle literature~\cite{barr2015oracle} distinguishes executing a program from deciding whether its outcomes are correct. GRACE-Bench connects requirements, runtime scenarios, and deterministic assertions, with reference and deliberately faulty implementations providing calibration evidence (Section~\ref{sec:judge}).

\section{GRACE-Bench\label{sec:bench}}

\subsection{Tasks and design rationale}
\label{sec:taskform}
\label{sec:rationale}

The evaluation set contains \NumTasks{} extension and repair tasks using 34 configured Godot 2D template paths. The tasks span ten primary gameplay genres (Figure~\ref{fig:genres} in Appendix~\ref{app:tasks}); platformers and runners account for 18 tasks and puzzle games for 8. Each task supplies a starter project, a \texttt{TASK.md} specification, and any referenced public observations. The agent modifies the project without access to the grading probe or reference solution. Tasks can share a game base, and the 34 paths are grouping identifiers rather than independent codebases. Appendix~\ref{app:construction} describes how the tasks were constructed.

The tasks require consistent behavior across interacting game mechanisms. In Task 48, for example, a pickup can change resource accounting, remain in the scene while occupying a quota slot, and subsequently free that slot for a deferred spawn whose placement depends on the vehicle's current position. The development requirement covers this sequence as well as the individual mechanisms. Some tasks also require inferring rules from observations: Task 3 supplies lantern brightness and pickup records while withholding the underlying oil-accounting rules. Its implementation must reproduce these observations through shared state. The task set thus covers both explicit interaction requirements and requirements that combine rule recovery with implementation.

\subsection{From task requirements to executable checks}
\label{sec:contract}

Each task's public contract specifies how tested objects can be reached, driven, and observed, together with the runtime environment, timing, tolerances, and determinism conditions. This contract can name resource paths, node groups, properties, or methods. These declared interfaces allow the same evaluation scenario to be applied to different implementations; implementation choices remain open within the specified interfaces.

The grading artifacts connect specification clauses to scenarios and named check outcomes. A private probe, installed after the agent finishes, initializes the required state, drives the tested objects, and records observations. Deterministic assertions compare those observations with the task's requirements. For example, Task 48's deferred-release check fills the quota, triggers a deferred spawn, frees a slot, and observes the released item's position against both the planned position and the car's current position. The expected placement and timing come from Section 4.4 of the public task specification.

The \NumChecks{} checks comprise 100 gate, 642 behavior, and 526 integration checks. All three layers assess the same development task (Table~\ref{tab:layers}). Behavior checks can already involve multiple systems; integration labels select additional required relationships and combined conditions. Retaining the outcomes of all three layers within each implementation supports analysis of which requirements still fail after all gate and behavior checks pass.

\begin{table}[t]
\centering
\small
\caption{Operational meanings of the three layers, illustrated with requirements from Task 48.}
\label{tab:layers}
\begin{tabularx}{\linewidth}{@{}l>{\raggedright\arraybackslash}X>{\raggedright\arraybackslash}X@{}}
\toprule
\textbf{Layer} & \textbf{Intended scope} & \textbf{Task 48 example} \\
\midrule
Gate & Runtime readiness and access through the declared interfaces. & The scene loads and the car, terrain, spawner, and public contract are available. \\
Behavior & Designated mechanisms and their boundary cases. & A collected object occupies its quota slot until it leaves the scene after the specified delay. \\
Integration & Required relationships, event ordering, and consistency across conditions. & Deferred release respects the freed quota and computes placement using the car's current position. \\
\bottomrule
\end{tabularx}
\end{table}

Only checks designated for scoring enter the roster. An expected scored check with a missing, unexecuted, or explicitly unmeasured result has an unresolved outcome. We retain valid passes, valid failures, and unresolved outcomes separately; an all-pass layer requires a valid pass for every expected check. Appendix~\ref{app:validity} gives the full rules.

\subsection{Scores and diagnostic dimensions}
\label{sec:scoring}
\label{sec:axes}

We rank models by \emph{Resolved}, the percentage of the 60 tasks for which every expected gate, behavior, and integration check has a valid pass. A single failure or unresolved check prevents a task from counting as resolved. This measures how often an agent meets the complete tested requirement.

To measure partial progress, we also report the \emph{dimension-weighted mean} (DW). Let $D_t$ denote the set of non-gate dimensions present in task $t$. The score $s_{t,d}$ for dimension $d$ is
\begin{equation}
s_{t,d}=\begin{cases}
1, & \text{if every behavior and integration check in dimension }d\text{ validly passes},\\
0, & \text{otherwise}.
\end{cases}
\label{eq:dimension-score}
\end{equation}
A failed or unmeasured check therefore gives its dimension zero credit.

An execution gap that cannot be assigned to individual checks, or a failed or unmeasured gate, sets the task score $S_t$ to zero. If every gate check validly passes, we weight each dimension by $1+n_{t,d}$, where $n_{t,d}$ is the number of integration checks assigned to dimension $d$ in task $t$. These counts are fixed by the task's check set. The weighted task score is
\begin{equation}
S_t=\frac{\displaystyle\sum_{d\in D_t}(1+n_{t,d})\,s_{t,d}}
{\displaystyle\sum_{d\in D_t}(1+n_{t,d})}.
\label{eq:task-score}
\end{equation}
DW averages $S_t$ equally over the 60 tasks and expresses the result as a percentage. Dimensions with more integration checks carry more weight. An implementation that fails one boundary case loses credit for that dimension but can still earn credit for others. Neither DW nor the layer-wise check rates affect the Resolved ranking.

Non-gate checks carry one of seven diagnostic dimensions (Table~\ref{tab:dimensions}); the dimensions present in a task form the set $D_t$ scored above. They are overlapping categories, not isolated abilities.

\begin{table}[t]
\centering
\small
\caption{The seven diagnostic dimensions and what their checks read.}
\label{tab:dimensions}
\begin{tabularx}{\linewidth}{@{}l>{\raggedright\arraybackslash}X@{}}
\toprule
\textbf{Dimension} & \textbf{What its checks read} \\
\midrule
Numeric & Quantities and curves: difficulty ramps, resource growth, and parameter schedules. \\
Timing & Event timing: cooldowns, timers, and frame-rate independence. \\
State & Modes and transitions: win and loss decisions, scoring, and state-machine switches. \\
Lifecycle & Creation and removal: spawning, object pooling, and off-screen cleanup. \\
Physics & Motion and collisions: collision layers, triggers, and rigid-body response. \\
Decision & The game's own decision rules, such as targeting, pursuit, and patrol; not the evaluated model's intelligence. \\
Visual & Objective graphical properties: asset specifications and runtime presentation, not aesthetic judgment. \\
\bottomrule
\end{tabularx}
\end{table}

\subsection{Grader calibration and supporting evidence}
\label{sec:judge}

Calibration links the proposed checks to implementations with known intended behavior. We inspect stored reference and deliberately faulty implementation records for all \NumTasks{} tasks. These records provide evidence about the grader.

\paragraph{Recorded acceptance and rejection.}
\label{sec:judge-reference}
\label{sec:judge-wrong}
All 60 reference implementations pass every scored check. A second implementation for each task also passes all checks in two evaluations (1,268 checks per evaluation across the 60 tasks). We selected 38 full-credit submissions and repaired 22 other submissions for this test. These alternatives test whether the grader accepts different implementations; their selection and repair make them unsuitable for estimating the false rejection rate. Repairs do not change the scores of the original submissions. Across 277 archived calibration controls, 276 produce at least one definite measured failure. The remaining control varies a draw sequence that the public specification leaves open and passes every scored check.

\paragraph{Scenario coverage.}
\label{sec:judge-coverage}
\label{sec:judge-nontarget}
\label{sec:judge-diversity}
\label{sec:judge-falsereject}
Scenario manifests link requirements to evaluation scenarios. A designated control provides evidence for a critical scenario when it passes every gate and fails a scored check mapped to that scenario in the same run. We find this evidence for 426 of 432 critical scenarios (503 control--scenario assignments). Six critical scenarios lack a qualifying recorded failure.

\section{Empirical Evaluation\label{sec:results}}

\subsection{Evaluation setup}
\label{sec:setup}

We evaluate 12 models on 60 tasks each, yielding 720 task--model answers, all of which enter the leaderboard. In 707 runs, the agent submits its project, indicating that it has finished editing; correctness is determined by the checks. The other 13 runs stop before submission because the model repeatedly fails to produce an executable action in the required format; in 12 of them, the rejected responses include output truncated at the maximum response length. We grade these 13 projects under the same rules. None resolves the task; 11 receive zero DW credit and two receive partial credit. Check-level diagnostics exclude them because an unsubmitted project may be an unfinished edit. None of the 13 passes every gate and behavior check, so their exclusion does not change the set of answers that pass every gate and behavior check (Section~\ref{sec:conditional}). The diagnostics retain every valid pass/fail observation from the 707 submitted answers, including observations from runs with other checks unavailable. Appendix~\ref{app:validity} summarizes the unresolved observations.

All runs use the same prompt templates and the mini-swe-agent 2.4.5 text-action protocol in isolated Docker projects with two CPU cores, 2\,GB memory, no network access, and a 300-second timeout for each command; grading is private and follows the solving session (Appendix~\ref{app:historicalprotocol}). No limit on steps or total time affected any run: the prompts state no such budget, and every run ended either with the agent's submission or, for the 13 runs above, after repeated format failures.

\subsection{Overall performance}
\label{sec:overall}

GPT-6 Astra resolves 42 of 60 tasks (70.0\%), followed by Claude Opus 5 with 36 (60.0\%) and Claude Fable 5 with 32 (53.3\%; Table~\ref{tab:leaderboard}). The top two differ by 10.0 percentage points, but the paired 95\% interval includes zero ($-3.3$ to $23.3$ points). Resolved and DW give the same top three but differ lower down the ranking (Kendall's $\tau_b=0.86$). For example, Qwen3.8-Max and GLM-5.3 both resolve 21 tasks (35.0\%), despite DW scores of 61.9\% and 49.2\%, respectively.

\begin{table}[!htbp]
\centering
\footnotesize
\caption{Models ranked by Resolved, the percentage of 60 tasks with a valid pass on every expected check. Ties share a rank. We resample tasks to estimate the 95\% interval for Resolved. DW is the secondary, partial-credit score (also in percent; Section~\ref{sec:scoring}). The last two columns count answers passing every gate and behavior check and, among those, answers with a measured integration failure. One answer each for GPT-6 Astra and Claude Opus 5 passes all gate and behavior checks but lacks an integration verdict. Table~\ref{tab:leaderboardextra} reports additional statistics.}
\label{tab:leaderboard}
\setlength{\tabcolsep}{4pt}
\begin{tabular}{@{}rlrcrrr@{}}
\toprule
\# & Model & \textbf{Resolved} $\uparrow$ & 95\% interval & DW $\uparrow$ & \shortstack{All gate and\\behavior pass} & \shortstack{Integration\\failure} \\
\midrule
1 & GPT-6 Astra & 70.0 & 58.3--81.7 & 88.6 & 47 & 4 \\
2 & Claude Opus 5 & 60.0 & 48.3--71.7 & 83.9 & 46 & 9 \\
3 & Claude Fable 5 & 53.3 & 40.0--66.7 & 78.5 & 44 & 12 \\
4 & Qwen3.8-Max & 35.0 & 23.3--46.7 & 61.9 & 32 & 11 \\
4 & GLM-5.3 & 35.0 & 23.3--46.7 & 49.2 & 25 & 4 \\
6 & GPT-5.6 Sol$^{\dagger}$ & 31.7 & 20.0--43.3 & 59.0 & 33 & 14 \\
7 & GPT-5.5 & 28.3 & 18.3--40.0 & 58.8 & 27 & 10 \\
8 & Kimi K3 & 16.7 & 8.3--26.7 & 42.5 & 21 & 11 \\
8 & DeepSeek-V4-Flash & 16.7 & 8.3--26.7 & 33.6 & 18 & 8 \\
10 & Claude Opus 4.8 & 11.7 & 5.0--20.0 & 36.6 & 15 & 8 \\
11 & GLM-5.2 & 6.7 & 1.7--13.3 & 36.3 & 15 & 11 \\
12 & Qwen3.7-Max$^{\dagger}$ & 1.7 & 0.0--5.0 & 10.9 & 2 & 1 \\
\bottomrule
\end{tabular}
\par\smallskip
\parbox{\linewidth}{\footnotesize $^{\dagger}$These models also participated in difficulty screening. Screening attempts are excluded from the leaderboard. Appendix~\ref{app:construction} reports the analysis without these models.}
\end{table}

\subsection{Integration failures after gate and behavior success}
\label{sec:conditional}

Of 707 submitted answers, 640 pass every gate and 325 also pass every behavior check. Among these 325, 103 have at least one measured integration failure (31.7\%; task-resampling 95\% interval 24.1--39.5\%), 220 pass every integration check, and two have no recorded failure but lack a valid measurement for one integration check. The failures span 39 tasks and all 12 models (Table~\ref{tab:leaderboard}). Restricting the analysis to the 679 submissions with complete measurements leaves 323 eligible answers, of which 103 (31.9\%) have a measured integration failure.

\paragraph{Reverse comparison.}
Conditioning in the reverse order, 282 answers pass every gate and integration check. Of these, 62 (22.0\%) fail at least one behavior check. The forward subset averages 9.0 valid integration checks per answer and the reverse subset averages 10.5 valid behavior checks. They cover 55 and 57 tasks, respectively, with 53 in common. The per-check failure rates are 228/2,929 (7.8\%) for integration in the forward subset and 117/2,954 (4.0\%) for behavior in the reverse subset.

\paragraph{Concentration and robustness.}
The five tasks with the most conditionally failing answers account for 34 of the 103 failures. Of the 103 answers, 51 fail exactly one integration check, 16 fail two, and 36 fail three or more. Holding the 325 eligible answers fixed and removing the three, ten, or twenty most frequently failed checks leaves 94 (28.9\%), 80 (24.6\%), or 61 (18.8\%) with a measured failure, respectively. Leaving out one model at a time gives 29.7--35.6\%, and leaving out one task at a time gives 30.0--32.5\% (Appendix~\ref{app:validity}).

\subsection{Layer and dimension profiles}
\label{sec:profiles}

\begin{figure}[t]
\centering
\includegraphics[width=0.85\linewidth]{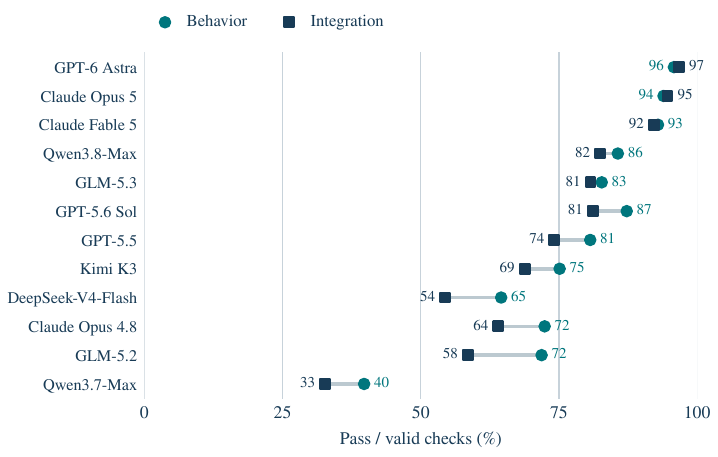}
\caption{Behavior and integration check-pass rates in Resolved order (Table~\ref{tab:leaderboard}). Each endpoint pools valid checks over that model's submitted answers, including answers that fail a gate. Unresolved checks are excluded.}
\label{fig:paired}
\end{figure}

Across the 707 submitted answers, valid check-pass rates are 92.9\% for gate, 78.6\% for behavior, and 73.4\% for integration. Ten models have lower integration than behavior rates. GPT-6 Astra (96.8\% versus 95.8\%) and Claude Opus 5 (94.6\% versus 93.9\%) have higher integration rates (Figure~\ref{fig:paired}). These rates pool valid checks within each model.

Across submitted answers, integration pass rates range from 70.1\% for timing to 76.2\% for visual requirements. Physics has the second-lowest rate (72.5\%). Appendix~\ref{app:dimensions} gives the model-by-dimension matrices and exact counts.

Among the 325 answers passing every gate and behavior check, all seven dimensions have measured integration failures. Timing has the highest failure rate per valid check (53/454, 11.7\%, in 44 answers). The other rates are 8.8\% for decision rules, 8.7\% for state, 8.3\% for lifecycle, 4.9\% for visual, 3.6\% for numeric, and 3.6\% for physics. Lifecycle accounts for 76 of 228 failed checks across 44 answers.

Averaging behavior-minus-integration pass rates within tasks and then weighting all 60 tasks equally gives a difference of 6.1 percentage points (95\% task-bootstrap interval 3.4--8.8). The difference is positive on 43 tasks. Appendix~\ref{app:sensitivity} gives the template-path and secondary-label analyses.

\section{Failure Analysis}
\label{sec:breaks}

We examine two submissions that pass every gate and behavior check. In Task 48 (fuel pickup), the GLM-5.3 answer passes 1/1 gate, 11/11 behavior, and 7/8 integration checks. A separate replay and the submitted code identify the source of a placement error. In Task 28 (rule zones), the GPT-6 Astra answer passes 1/1, 19/19, and 17/19. Its recorded outcomes show how motion after respawn differs from the specified behavior.

\subsection{Deferred spawning fails to find the vehicle}
\label{sec:case48}

\paragraph{Requirement and scenario.}
Task 48's public specification requires a deferred item to spawn at
\[
x_{\mathrm{release}}=\max(x_{\mathrm{planned}},\,x_{\mathrm{car}}+500)
\]
within a tolerance of $\pm4$ pixels after a quota slot becomes available. The probe drives quota deferral and release under two vehicle positions. In the condition shown in Figure~\ref{fig:evidence}, the planned position is $22{,}500$ and the car is at $23{,}000$, so the required release position is $23{,}500$.

\paragraph{Observed failure and cause.}
The archived GLM-5.3 answer passes every gate and behavior check but releases the can at $22{,}500$. A separate replay of this evaluated scenario reproduces the position mismatch, while the reference implementation releases it at $23{,}500$. The answer's can is therefore 500 pixels behind the car, where the task requires it to be 500 pixels ahead. Release timing and terrain-relative height meet the checked requirements in this scenario.

The submitted placement formula is correct. Its vehicle lookup, however, searches the spawner's ancestor nodes while the car is a sibling. The lookup fails and defaults the car position to zero, yielding $\max(22{,}500,\,0+500)=22{,}500$. This case connects a public requirement to a concrete defect in the state supplied across systems. The recorded earlier-layer passes coexist with that defect; they do not establish that the formula receives the correct runtime inputs. Appendix~\ref{app:case48} records the replay scope and evidence provenance.

\subsection{Residual motion after respawn}
\label{sec:case28}

Task 28 requires the player to lose active wind and gravity effects at respawn. By the first physics frame after a life is lost, the specification requires horizontal speed without input to be at most 2 pixels per second. Two integration checks on the GPT-6 Astra submission exceed this bound.

In the wind-zone scenario, lives drop from four to three. The recorded horizontal speed is 4.33 pixels per second after respawn, although the subsequent jump apex (226.6 pixels) lies within the required $232.9\pm16$ pixels. In the combined wind and gravity scenario, horizontal speed is again 4.33, and the jump apex is 126.8 pixels. Two evaluations give the same readings. The readings locate the discrepancy in motion after respawn (Appendix~\ref{app:case28}).

\subsection{Diagnostic value for task evaluation}
\label{sec:diagnosticvalue}

The named checks identify requirements to inspect in submissions whose prerequisites and designated behaviors pass. In Task 48, the screenshot replay and vehicle lookup identify a cause for incorrect placement. In Task 28, observations locate the discrepancy in motion immediately after respawn.

\paragraph{What these failures indicate.}
Of 103 answers with a conditional integration failure, 52 fail at least two integration checks. The failures occur in 39 of the 55 tasks with eligible submissions and affect all 12 models. Timing requirements fail most frequently per valid integration check (11.7\%). Lifecycle requirements contribute the most individual failed checks (76 of 228).

\paragraph{How reliable these verdicts are.}
All 60 primary and 60 alternative implementations pass every scored check. Of 277 archived calibration controls, 276 have a definite measured failure. The critical-scenario audit finds a failure on a mapped check after gate success for 426 of 432 scenarios. Among model submissions, 80 of the 325 eligible answers (24.6\%) still have a measured failure after removing the ten most frequently failed integration checks. Leaving out one model gives 29.7--35.6\% and leaving out one task gives 30.0--32.5\%.

\section{Conclusion}
\label{sec:conclusion}

GRACE-Bench evaluates whether coding agents can meet game-development requirements in which several systems must work together, using 60 existing-project tasks and 1,268 scored executable checks. Across 12 models, 103 of 325 submissions passing every gate and behavior check fail at least one integration check. Of the remaining submissions, 220 pass every scored check and two have an unresolved integration outcome. Runtime evidence connects the examined failures to concrete gameplay discrepancies, including a deferred fuel can placed behind the vehicle because its spawner fails to find the vehicle and uses a zero position. Because the same scored checks apply to every answer for a task, the same tasks and checks can be rerun to test whether later agents improve at meeting complete requirements, rather than individual mechanisms alone.

\section*{AI Use Statement}

We used generative AI tools to help revise the paper, analyze results, and find related work. LLMs also generated the benchmark tasks through the pipeline described in Appendix~\ref{app:construction}. They produced the task designs, reference solutions, task statements, measurements, probes, rubrics, faulty implementations, and audits, and they screened task difficulty. The pipeline requires human approval of each task design, a human final reading of each task statement, and human acceptance of each finished task; humans also arbitrate escalated disagreements. The authors take responsibility for the final content of this paper, including text and artifacts produced with the aid of generative AI.

\section*{Ethics Statement}

The tasks are built from open-source Godot projects. In accordance with their licenses, the task package identifies each task's source project and includes its license, and we comply with the corresponding license obligations.

\section*{Reproducibility Statement}

All 60 tasks are available on \href{https://huggingface.co/datasets/skylenage-ai/GraceBench}{Hugging Face}. Appendix~\ref{app:validity} defines the outcome and resampling rules, Appendix~\ref{app:construction} describes task construction, and Appendix~\ref{app:tasks} lists the scored checks by task and layer.

\section*{Acknowledgments}

This work is supported by the Fundamental and Interdisciplinary Disciplines Breakthrough Plan of the Ministry of Education of China (No.~JYB2025XDXM101) and the National Natural Science Foundation of China (No.~62332001).

\bibliographystyle{iclr2027_conference}
\bibliography{references}

\clearpage
\appendix
\section{Measurement Definitions}
\label{app:validity}

\paragraph{Check outcomes.}
Each expected check has one of three outcomes: a valid pass, a valid failure, or unresolved. A check is unresolved when it has no usable result, for example because the result is missing, duplicated, malformed, or marked unscored, or because the check could not run. Unresolved checks count neither as passes nor as failures. For a set of checks $C$, the diagnostic rate is
\[
R(C)=\frac{\#\{\text{valid passes in }C\}}
{\#\{\text{valid passes in }C\}+\#\{\text{valid failures in }C\}},
\]
which is undefined when the denominator is zero. A layer passes only if every expected check in it is a valid pass. An answer has an integration failure if at least one of its integration checks is a valid failure.

\paragraph{Unresolved checks in this evaluation.}
Of the 707 submitted answers, 679 have valid outcomes for every expected scored check. The remaining 28 submissions span ten tasks and have 158 unresolved observations (91 behavior and 67 integration). These include skipped dependent checks and checks whose setup or observation did not establish a verdict. Of the 28, 18 fail a gate, ten pass every gate, and five earn partial DW credit. Among the 325 submissions passing every gate and behavior check, two Task 1 submissions (GPT-6 Astra and Claude Opus 5) have an unresolved same-species relay lifecycle check and pass their other 26 checks. Table~\ref{tab:exactlayers} gives layer totals.

\begin{table}[htbp]
\centering
\small
\caption{Check outcomes by layer for the 707 submitted answers. Unresolved denotes a scored check without a valid verdict. Valid is Pass plus Fail, and Rate is Pass divided by Valid.}
\label{tab:exactlayers}
\begin{tabular}{@{}lrrrrr@{}}
\toprule
Layer & Pass & Fail & Unresolved & Valid & Rate (\%) \\
\midrule
Gate & 1,091 & 84 & 0 & 1,175 & 92.9 \\
Behavior & 5,857 & 1,599 & 91 & 7,456 & 78.6 \\
Integration & 4,492 & 1,628 & 67 & 6,120 & 73.4 \\
\bottomrule
\end{tabular}
\end{table}

\paragraph{Resampling.}
For task-based 95\% intervals, we draw 60 tasks with replacement 10,000 times and take the 2.5th and 97.5th percentiles of the recomputed statistic. A task drawn twice counts twice. For Resolved, we use the same task draws for all models (NumPy PCG64, seed 20260925) and compute the paired difference within each draw. Appendix~\ref{app:sensitivity} separately resamples the 34 template paths. The check-removal analysis in Section~\ref{sec:conditional} ranks integration checks by how many of the 325 eligible answers fail them, breaking ties first by ascending task number in Table~\ref{tab:roster} and then by check name, removes the $k$ highest-ranked checks, and reclassifies every answer.

\section{Historical Leaderboard Protocol}
\label{app:historicalprotocol}

\paragraph{Sources of check outcomes.}
We used the same 720 recorded projects throughout. For 701 projects we used new evaluations, and for 12 the grader was unchanged. Five projects retained their archived outcomes in full, and two retained an archived outcome for one check each. We applied the same scoring rules to all 720 sets of outcomes. An earlier version ranked models by DW. After reviewing the results, we chose Resolved as the primary metric to distinguish complete solutions from partial credit. We report both measures in Table~\ref{tab:leaderboard}.

\paragraph{Execution records.}
Configuration metadata are readable in all 720 trajectories. All 720 record mini-swe-agent version 2.4.5\footnote{Software source: \url{https://github.com/SWE-agent/mini-swe-agent}.}. They specify Docker with two CPU cores, 2\,GB memory, no container network, a 300-second command timeout, and image tag \texttt{grace-bench:latest}. All readable records share the same system/task-template hashes for a single-bash-action protocol that permits agent-initiated Godot self-tests; the historical driver installs the private probe after solving. This is not interactive access to the hidden grader. None of the 720 trajectories reports a \texttt{TimeExceeded} or \texttt{LimitsExceeded} terminal state.

\paragraph{Trajectory text tokens.}
We estimate text volume from the complete trajectories of all 720 leaderboard answers using \texttt{tiktoken} 0.13.0 with \texttt{o200k\_base} for every model. Input counts system and user messages, including tool observations and corrective feedback; output counts all assistant replies, retained reasoning, and recorded format-error replies within that answer. Each message is counted once, without accumulating replayed history or combining separate answers. Duplicated response metadata and reasoning copied into content are counted once. Unrecorded reasoning and API framing are excluded. Only DeepSeek-V4-Flash and GLM-5.3 have separately retained reasoning in some records, so these estimates describe recorded text volume rather than comparable billed usage. Token medians use all 60 answers for every model, including answers ending in a format error.

\begin{table}[htbp]
\centering
\small
\caption{Additional leaderboard statistics, in the order of Table~\ref{tab:leaderboard}. Almost resolved is the percentage of 60 tasks where all gates pass and at least 95\% of a task's valid non-gate checks pass; it includes resolved tasks. Rounds and Minutes are medians over all 60 answers; elapsed time includes adapter overhead. Input and Output are estimated complete-trajectory text tokens (k = 1,000), with medians over all 60 answers for each model. Each message is counted once, without accumulating replayed history. Recorded reasoning is included where available. These text volumes are not API usage totals.}
\label{tab:leaderboardextra}
\begin{tabular}{@{}rlrrrrr@{}}
\toprule
\# & Model & Almost $\uparrow$ & Rounds & Min. & Input (k) & Output (k) \\
\midrule
1 & GPT-6 Astra & 76.7 & 19.0 & 13.5 & 25.8 & 9.6 \\
2 & Claude Opus 5 & 71.7 & 59.5 & 131.5 & 35.1 & 30.8 \\
3 & Claude Fable 5 & 63.3 & 33.0 & 96.1 & 21.8 & 28.6 \\
4 & Qwen3.8-Max & 40.0 & 113.5 & 213.0 & 52.1 & 51.4 \\
4 & GLM-5.3 & 38.3 & 142.0 & 242.3 & 57.7 & 316.7 \\
6 & GPT-5.6 Sol & 33.3 & 18.0 & 7.1 & 26.1 & 6.3 \\
7 & GPT-5.5 & 33.3 & 28.0 & 16.8 & 30.9 & 9.1 \\
8 & Kimi K3 & 23.3 & 71.5 & 193.5 & 39.2 & 37.8 \\
8 & DeepSeek-V4-Flash & 21.7 & 86.0 & 71.4 & 51.7 & 320.3 \\
10 & Claude Opus 4.8 & 11.7 & 52.5 & 34.2 & 22.3 & 57.5 \\
11 & GLM-5.2 & 13.3 & 249.0 & 143.4 & 83.5 & 82.0 \\
12 & Qwen3.7-Max & 1.7 & 51.0 & 51.8 & 33.8 & 22.7 \\
\bottomrule
\end{tabular}
\end{table}

\section{Detailed Recorded Cases}
\label{app:cases}

Task numbers follow the roster in Appendix~\ref{app:tasks}. The Task 48 replay provides images and a code-level diagnosis. The Task 28 records give the measured movement outcomes after respawn.

\subsection{Task 48: replay scope and provenance}
\label{app:case48}

The case uses the GLM-5.3 answer for \texttt{GD-DEV-074}. Its full evaluation reports gate 1/1, behavior 11/11, and integration 7/8. Section 4.4 of its public \texttt{instruction.md} requires the deferred placement formula stated in Section~\ref{sec:case48}, terrain-relative height, and entry within two physics frames of the release signal.

The separate replay assembles the stored project and changed files and invokes the existing probe's scene-readiness and deferred-release checks. It reproduces both the planned-position and car-ahead conditions. The car-ahead condition records planned $x=22{,}500$, car $x=23{,}000$, and required $x=23{,}500$; the answer releases at $22{,}500$ and the reference at $23{,}500$. The submitted \texttt{collectible\_spawner.gd} contains the correct placement formula but supplies zero when the ancestor-only car lookup fails.

The replay uses the controlled evaluation scenario, including its vehicle positioning, rather than a continuous natural-driving sequence. Only two checks are replayed; the full layer counts in Section~\ref{sec:breaks} come from the full evaluation. Screenshots are taken after the scenario returns, with the game paused and camera smoothing reset. Identical cropping and annotations are applied without repositioning game objects.

\subsection{Task 28: wind and gravity effects after respawn}
\label{app:case28}

The public rule-zone contract specifies a no-input horizontal speed of at most 2 pixels per second after respawn and a flat-ground jump apex of $232.9\pm16$ pixels. In two independent evaluations, \texttt{respawn\_purges\_zone\_state} records a pre-death wind speed of 190 and post-respawn horizontal speed of 4.33 pixels per second, with an apex of 226.6 pixels.

In the combined test, the established jump slope was 2,170 and wind speed 190 before death. After lives dropped from four to three, the horizontal speed was 4.33 and the apex 126.8. The fresh zone pair subsequently gave a slope of 2,170. The combined check, \texttt{respawn\_combo\_full\_purge}, and the wind-zone check were the only failures for this answer.

\section{Additional Dimension Comparisons}
\label{app:dimensions}

\begin{figure}[t]
\centering
\includegraphics[width=\linewidth]{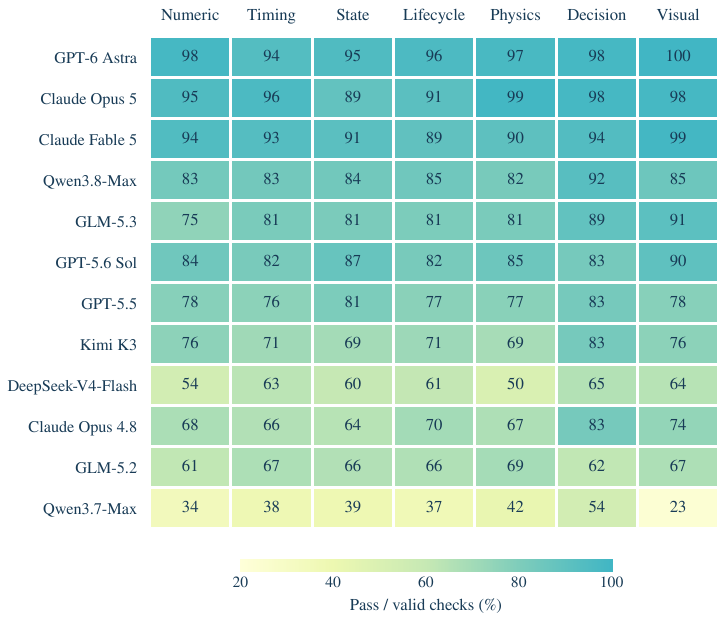}
\caption{Model-by-dimension comparison across behavior and integration checks together. Values are rounded percentages of valid checks passed; color runs linearly from 20 to 100, a shared range rounded outward to multiples of ten. Decision denotes the game's own decision rules, not general model intelligence. Figure~\ref{fig:integrationdimensions} gives the integration-only matrix.}
\label{fig:dimensions}
\end{figure}

\begin{figure}[ht]
\centering
\includegraphics[width=\linewidth]{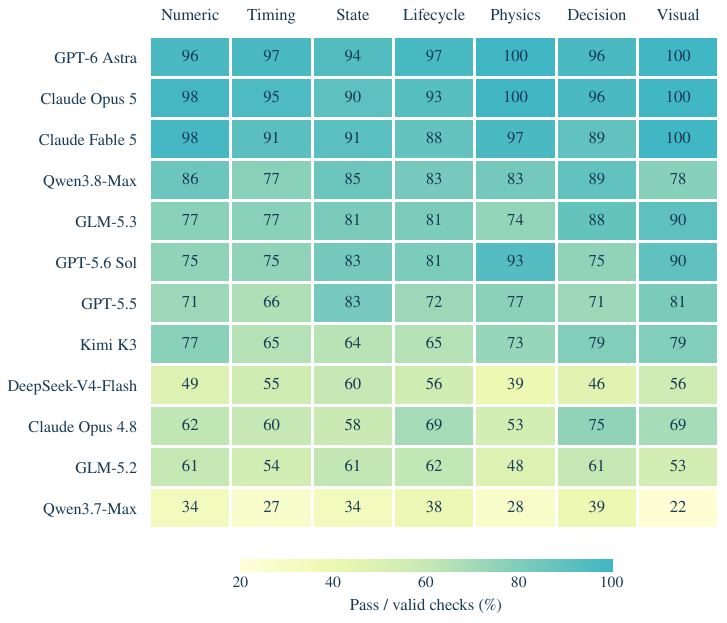}
\caption{Integration-only model-by-dimension matrix. The color scale (20 to 100) and row order match Figure~\ref{fig:dimensions}. A cell pools valid checks in that model--dimension combination.}
\label{fig:integrationdimensions}
\end{figure}

\begin{figure}[t]
\centering
\includegraphics[width=\linewidth]{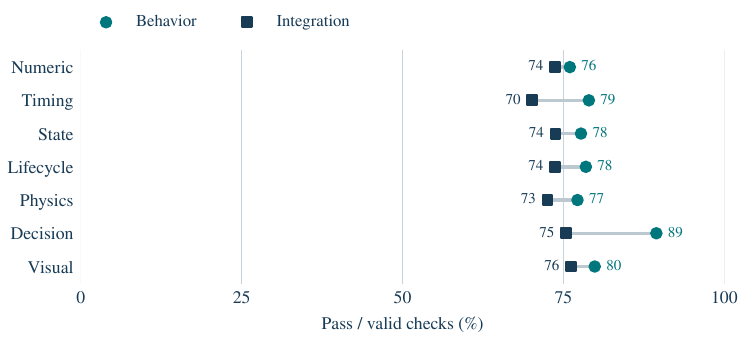}
\caption{Behavior and integration within each diagnostic dimension, pooled over submitted answers. These compare different designated checks rather than matched variants of the same check. Timing and physics have the lowest integration rates.}
\label{fig:sevendim}
\end{figure}

These profiles use all submitted answers. Figure~\ref{fig:dimensions} pools behavior and integration checks, while Figure~\ref{fig:integrationdimensions} restricts the matrix to integration. Figure~\ref{fig:sevendim} compares the two layers within each diagnostic dimension, and Table~\ref{tab:dimensioncounts} reports exact valid and unresolved counts.

\begin{table}[t]
\centering
\small
\caption{Exact dimension counts over submitted answers, for the dimensions defined in Table~\ref{tab:dimensions}. P/F/U denote valid pass, valid failure, and unresolved observations.}
\label{tab:dimensioncounts}
\begin{tabular}{@{}lrrrrrr@{}}
\toprule
& \multicolumn{3}{c}{Behavior} & \multicolumn{3}{c}{Integration} \\
\cmidrule(lr){2-4}\cmidrule(l){5-7}
Dimension & P & F & U & P & F & U \\
\midrule
Numeric & 883 & 279 & 14 & 476 & 170 & 8 \\
Timing & 1489 & 397 & 16 & 714 & 304 & 22 \\
State & 785 & 225 & 18 & 894 & 318 & 6 \\
Lifecycle & 992 & 272 & 19 & 1390 & 497 & 26 \\
Physics & 673 & 199 & 13 & 256 & 97 & 4 \\
Decision & 254 & 30 & 0 & 251 & 82 & 0 \\
Visual & 781 & 197 & 11 & 511 & 160 & 1 \\
\bottomrule
\end{tabular}
\end{table}

\section{Sensitivity to Task Grouping and Check Labels}
\label{app:sensitivity}

\subsection{Task and template-path weighting}

The behavior-minus-integration gap, averaged within answers, then within tasks and equally over the 60 tasks, is 6.1 percentage points. It is positive for 43 tasks. The 95\% percentile interval from 10,000 task resamples is 3.4--8.8 points. Giving equal weight instead to the 34 template-path means produces a gap of 5.9 points (2.4--9.1). These intervals concern differences in check-pass rates. The next analysis instead counts submissions with at least one integration failure.

\subsection{Conditional failures by template path}
\label{app:conditionalpaths}

Several tasks share a starting project. To check whether a few projects account for the conditional failures, we group tasks by their configured template paths (Table~\ref{tab:conditionalpaths}). The 325 submissions that pass every gate and behavior check span 55 tasks on 32 of the 34 paths. The 103 submissions with a measured integration failure span 39 tasks on 28 paths. The largest contributor, \texttt{super\_bread\_girl}, accounts for 15 failures (14.6\%); the five largest together account for 41 (39.8\%).

Omitting one path at a time, including all its tasks and submissions, gives failure rates of 29.0--33.0\%. Giving equal weight to each of the 32 paths with eligible submissions gives 33.8\%, compared with 31.7\% when each eligible submission has equal weight.

For each of 10,000 bootstrap samples, we draw 34 paths with replacement from all 34, retaining every task and model on each sampled path. We divide the total number of eligible submissions with a measured integration failure by the total number eligible in that sample. The 2.5th and 97.5th percentiles are 24.3\% and 40.3\% (NumPy PCG64, seed 20260925), close to the task-based interval of 24.1--39.5\%.

\begin{table}[!htbp]
\centering
\small
\caption{Integration outcomes by project path, omitting the common \texttt{games/} prefix. Eligible submissions pass all gate and behavior checks. The failure rate divides submissions with a measured integration failure by eligible submissions, including unresolved cases in the denominator. Two paths have no eligible submissions.}
\label{tab:conditionalpaths}
\setlength{\tabcolsep}{4pt}
\begin{tabular}{@{}lrrrrr@{}}
\toprule
Template path & Eligible & Failed & All passed & Unresolved & Failed (\%) \\
\midrule
\texttt{super\_bread\_girl} & 22 & 15 & 7 & 0 & 68.2 \\
\texttt{hwtycoon} & 12 & 9 & 3 & 0 & 75.0 \\
\texttt{flick} & 16 & 7 & 9 & 0 & 43.8 \\
\texttt{crystal\_dash} & 11 & 5 & 6 & 0 & 45.5 \\
\texttt{space\_massacre} & 8 & 5 & 3 & 0 & 62.5 \\
\texttt{blokki} & 7 & 5 & 2 & 0 & 71.4 \\
\texttt{tower\_defense} & 21 & 4 & 17 & 0 & 19.0 \\
\texttt{spellweavers} & 20 & 4 & 16 & 0 & 20.0 \\
\texttt{olesa} & 16 & 4 & 12 & 0 & 25.0 \\
\texttt{survivors\_clone} & 16 & 4 & 12 & 0 & 25.0 \\
\texttt{duel\_defense} & 11 & 4 & 7 & 0 & 36.4 \\
\texttt{moddable\_platformer} & 9 & 4 & 5 & 0 & 44.4 \\
\texttt{metroidvania} & 22 & 3 & 19 & 0 & 13.6 \\
\texttt{ovo\_mania} & 19 & 3 & 16 & 0 & 15.8 \\
\texttt{speedrun\_platformer} & 10 & 3 & 7 & 0 & 30.0 \\
\texttt{super\_soccer} & 10 & 3 & 7 & 0 & 30.0 \\
\texttt{farming\_sim} & 9 & 3 & 6 & 0 & 33.3 \\
\texttt{ant\_colony\_tycoon} & 16 & 2 & 14 & 0 & 12.5 \\
\texttt{tetris} & 12 & 2 & 10 & 0 & 16.7 \\
\texttt{numbercluck} & 10 & 2 & 8 & 0 & 20.0 \\
\texttt{portal\_golf} & 9 & 2 & 7 & 0 & 22.2 \\
\texttt{asteroids} & 8 & 2 & 6 & 0 & 25.0 \\
\texttt{sokoban} & 4 & 2 & 2 & 0 & 50.0 \\
\texttt{tiny\_wizard} & 2 & 2 & 0 & 0 & 100.0 \\
\texttt{lightbound} & 4 & 1 & 3 & 0 & 25.0 \\
\texttt{beat\_em\_up} & 2 & 1 & 1 & 0 & 50.0 \\
\texttt{contra\_runngun} & 2 & 1 & 1 & 0 & 50.0 \\
\texttt{hill\_climb} & 2 & 1 & 1 & 0 & 50.0 \\
\texttt{deck\_builder} & 8 & 0 & 8 & 0 & 0.0 \\
\texttt{exponaut} & 4 & 0 & 4 & 0 & 0.0 \\
\texttt{cornucobia} & 2 & 0 & 0 & 2 & 0.0 \\
\texttt{soccer\_course} & 1 & 0 & 1 & 0 & 0.0 \\
\texttt{farming\_2d} & 0 & 0 & 0 & 0 & --- \\
\texttt{match3\_basic} & 0 & 0 & 0 & 0 & --- \\
\midrule
Total & 325 & 103 & 220 & 2 & 31.7 \\
\bottomrule
\end{tabular}
\end{table}

\subsection{Grouping by secondary diagnostic labels}

Each rubric check declares a primary dimension and a secondary field. The secondary field mixes diagnostic dimensions with test-design tags such as boundary and ordering. We count only dimension entries to describe the check's declared diagnostic breadth, then group valid outcomes by this count (Table~\ref{tab:coupling}). This is a comparison of existing labels, with different checks and tasks represented in each group.

Behavior pass rates fall from 992/1,214 (81.7\%) at zero secondary dimensions to 52/80 (65.0\%) at four. Groups zero through two account for 77.5\% of valid behavior and integration checks. The integration point estimate is lower in groups zero through three, and higher in group four (68.5\% versus 65.0\%). All five task-clustered difference intervals include zero.

Across all valid checks the pooled behavior-minus-integration gap is 5.2 percentage points. On the shared strata, reweighting behavior pass rates to the integration distribution gives a gap of 3.5 points. Group sizes and task composition differ across strata.

\begin{table}[!htbp]
\centering
\small
\caption{Check-pass rates over submitted answers, stratified by the number of secondary \emph{dimensions} a check declares. The rubric's secondary field also carries test-design tags; those are excluded, so the count summarizes declared diagnostic breadth. Rates are passes over valid outcomes; unresolved checks are excluded. Behavior checks in this roster declare at most four secondary dimensions and integration checks at most five, so the two layers share strata 0--4. Differences are integration minus behavior, with 95\% intervals from 10,000 resamples of the 60 tasks, retaining draws with valid observations in both groups (checks within a task are not independent draws).}
\label{tab:coupling}
\begin{tabular}{@{}lrrrrrr@{}}
\toprule
Secondary & \multicolumn{2}{c}{Behavior} & \multicolumn{2}{c}{Integration} & \multicolumn{2}{c}{Difference} \\
\cmidrule(lr){2-3}\cmidrule(lr){4-5}\cmidrule(l){6-7}
dimensions & rate & valid & rate & valid & pp & 95\% interval \\
\midrule
0 & 81.7\% & 1,214 & 78.2\% & 606 & $-3.5$ & $[-10.4, 1.6]$ \\
1 & 81.4\% & 1,918 & 76.4\% & 1,027 & $-5.0$ & $[-10.8, 0.1]$ \\
2 & 77.7\% & 3,088 & 73.6\% & 2,671 & $-4.0$ & $[-8.9, 0.7]$ \\
3 & 73.8\% & 1,156 & 70.2\% & 1,347 & $-3.6$ & $[-11.4, 4.7]$ \\
4 & 65.0\% & 80 & 68.5\% & 457 & $+3.5$ & $[-22.6, 26.8]$ \\
5 & --- & 0 & 66.7\% & 12 & --- & --- \\
\bottomrule
\end{tabular}
\end{table}

\clearpage
\section{Task Construction Pipeline}
\label{app:construction}

\begin{figure}[!ht]
\centering
\includegraphics[width=\linewidth]{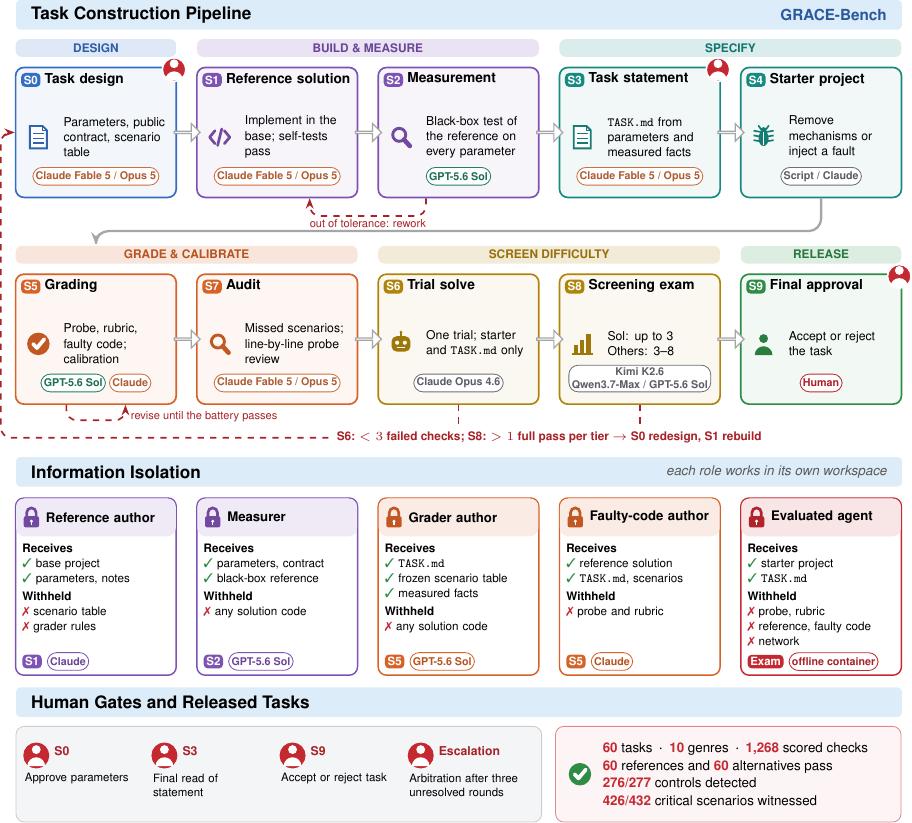}
\caption{\textbf{Task construction pipeline.} Top: stages in execution order. Stage numbers follow the production records, so the audit (S7) runs before the trial solve (S6). Labels identify the models or trial protocol for each stage, and red badges mark human gates. Dashed arrows are revision loops: measured mismatches return to S1, calibration failures repeat S5, and tasks that screening finds too easy go back to S0. Middle: what each construction role receives and what it is denied. Bottom: human gates and summary counts for the released tasks.}
\label{fig:pipeline}
\end{figure}

Each task passes through ten stages, S0--S9, shown in Figure~\ref{fig:pipeline}. A separate session with a fixed role instruction and its own workspace carries out each stage. Every stage leaves files on disk, and later stages read those files rather than earlier conversations. A scheduler advances a task only when the current stage's machine checks pass. Failures return the task to the responsible stage, and disagreements that stay unresolved after three rounds go to a human.

\paragraph{Base projects.}
Tasks start from public Godot~4 2D projects written in GDScript. A project qualifies only if its code carries a permissive license (MIT, Apache-2.0, or CC0), its assets are checked separately, it has roughly 10 to 100 script files, and at least three runtime systems in it can interact. We screened 94 repositories and rated 37 as fully suitable. Popularity was not a criterion. A widely copied project is more likely to appear in training data, so its tasks require larger behavioral changes. Every task changes the base behavior, and the design records each parameter's original and modified value.

\paragraph{Design, reference, and measurement (S0--S2).}
In S0 a designer writes a parameter file. Each measurable parameter records six fields:
\begin{itemize}
\item the value;
\item the tolerance (zero for exact quantities);
\item the start and end anchors of the measurement;
\item what is observed;
\item how to report a measurement that could not be taken.
\end{itemize}
The file also contains a public contract stating how the tested objects are reached, driven, and observed. A scenario table lists at least twelve scenarios in eight categories, and at least 40\% of them are boundary cases; 58 of the 60 tasks were built under this scenario rule. A schema check sends incomplete drafts back to the designer. A human approves the design before building starts. In S1 a developer implements the reference solution in the base project. The grading workspace is built by the same function as this development workspace. In S2 a measurer first submits a measurement plan that names, for each parameter, how it will be driven, where sampling starts and stops, and how failures will be reported. The plan is reviewed against the parameter file before any measurement runs. The measurer then tests the running reference as a black box. Each parameter is marked as a match, a mismatch, or not measured. Mismatches return to S1 for rework. Failed measurements return to the measurer, because a failure to measure is not evidence that the behavior is wrong.

\paragraph{Statement and starter (S3--S4).}
S3 drafts \texttt{TASK.md} from the parameter file and the measured behavior. The statement describes the required behavior, but it does not name scenarios or checks. If the inputs to the statement are unchanged, the approved statement is reused. If they change, a new draft must come with a diff against the previous one. A human reads the final statement before it is frozen. S4 builds the starter project. For extension tasks, it removes the target mechanisms from the reference. For repair tasks, a separate author introduces a localized defect or removes part of an existing feature.

\paragraph{Grading and calibration (S5, S7).}
In S5 a grader author writes the probe and rubric using only \texttt{TASK.md}, the frozen scenario table, and the measured facts. The rubric maps every check to scenarios and covers every scenario. A separate author creates faulty implementations by modifying the reference to violate specific behavioral requirements. Some edits are local, while others span multiple files. Each faulty implementation comes with a matrix that pairs it with the boundaries the statement emphasizes. Critical scenarios also need targeted witness implementations. The construction protocol specifies the following calibration targets:
\begin{itemize}
\item the reference passes every check;
\item the starter fails the checks it targets;
\item each faulty implementation fails a check mapped to its scenario;
\item a rerun of the reference agrees check by check;
\item any alternative reference also passes every check.
\end{itemize}
Section~\ref{sec:judge} reports measured coverage in the evaluated release. S7 searches for missing scenarios and reviews the probe against the statement. Changes to the probe trigger calibration.

\paragraph{Difficulty screening (S6, S8).}
After calibration, the S6 protocol calls for one trial per task version with Claude Opus 4.6. The solver receives only the starter project and \texttt{TASK.md}; grading follows the session. Fewer than three failed checks send the task back to S0 for redesign. Otherwise, a reviewer checks whether the failures suggest an ambiguous statement or a faulty probe and refers suspected problems to a human.

The standard S8 protocol tests GPT-5.6 Sol first, for up to three valid attempts. Kimi K2.6 and Qwen3.7-Max each start with three attempts. A tier with no full pass in its first three attempts stops. Exactly one full pass extends either of the latter two tiers to at most eight attempts in total. A second full pass in any tier immediately sends the task back to S0. Invalid attempts are repeated and do not count. Redesign changes the target mechanism, the injected defect, or the dependencies among systems. The task is then rebuilt from S1 onward. We describe the stopping rules rather than assuming that every task used the maximum number of attempts; final S8 reports are available for 58 of the 60 tasks.

\paragraph{Recorded redesigns.}
Of the 60 retained tasks, 36 underwent at least one redesign. We counted 75 redesigns, with at most four per task. S6 triggered 29 and S8 triggered two. The other 44 followed a pre-build review: Qwen3.7-Max read the parameter file with numerical targets hidden and described how it would implement each requirement. A reviewer returned the design if that approach appeared likely to fail fewer than three checks at S6.

\paragraph{Selection effects.}
Screening attempts are separate from the 720 evaluation runs. Two screening models, GPT-5.6 Sol and Qwen3.7-Max, also appear in Table~\ref{tab:leaderboard}. Filtering out tasks these models could solve repeatedly may depress their scores. Excluding both leaves 290 submissions passing every gate and behavior check: 200 pass all checks, 88 have a measured integration failure, and two have an unresolved outcome. The conditional failure rate is 30.3\% (88/290), compared with 31.7\% for all 12 models.

\paragraph{Information isolation.}
Each role sees only the files it needs (Figure~\ref{fig:pipeline}, middle):
\begin{itemize}
\item The reference author cannot read the scenario table or the grader rules.
\item The measurer and the grader author receive no solution code.
\item The authors of faulty implementations do not see the probe or rubric.
\end{itemize}
Solutions and grading tools also come from different model families. Claude models write the references and faulty implementations, while GPT-5.6 Sol writes the measurements, probes, and rubrics. As a result, a reference solution and the checks that accept it always come from different model families. During construction, isolation comes from each workspace's contents and from the role instructions; there is no operating-system sandbox. In the evaluation, agents run in network-disabled containers that hold only the starter project and \texttt{TASK.md}, and the probe is installed after the session ends.

\paragraph{Human role.}
The pipeline requires human approval at three gates: the S0 parameter design, the final reading of \texttt{TASK.md} in S3, and final acceptance in S9. Humans also arbitrate escalated disagreements. Everything else is automated. The review interface exposes each gate as an explicit action and records every approval in an audit log.

\paragraph{Construction models and exam performance.}
Most task designs, reference solutions, statements, faulty implementations, and audits were produced by Claude Fable 5. Claude Opus 5 took over these roles after a model switch partway through construction. GPT-5.6 Sol produced the measurements, probes, and rubrics. For five tasks, the reference was finished in separate Claude Code maintenance sessions. All three construction models also appear in the evaluation. Having built a task does not mean a model can solve it in the exam setting. During construction the models had the full design documents, no time limit, and repeated rounds of feedback from measurement, calibration, and review; the construction logs record more than 8,000 Claude sessions across the 60 tasks. In the evaluation, each answer comes from a single session that sees only the starter project and \texttt{TASK.md} and gets no feedback from the checks.

\section{Task Roster and Check Allocation}
\label{app:tasks}

\begin{figure}[ht]
\centering
\includegraphics[width=0.8\linewidth]{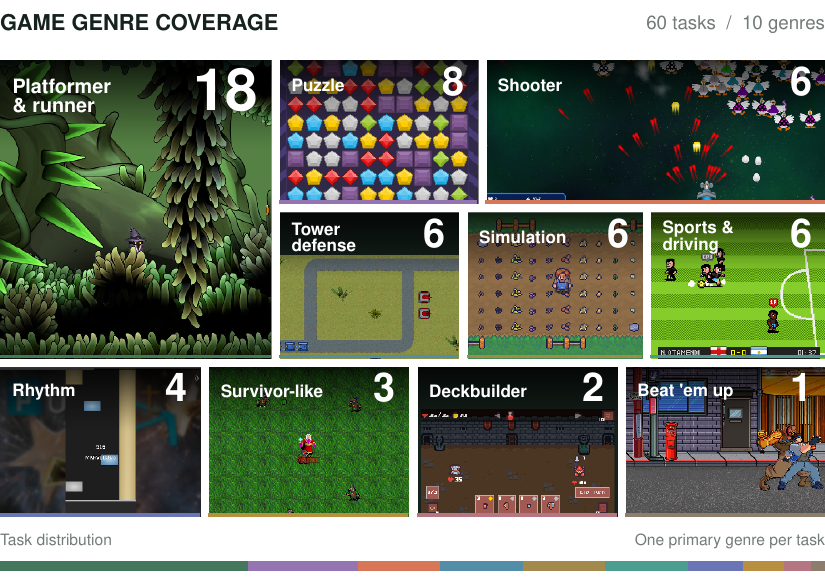}
\caption{\textbf{Task distribution across ten primary game genres.} Numbers give task counts. The bottom strip shows task proportions using the colors beneath the screenshots. Each task has one primary genre, based on its game template. Screenshots come from project authors or local gameplay captures; their sizes do not encode frequency.}
\label{fig:genres}
\end{figure}

Table~\ref{tab:roster} maps each task number to its public dataset ID and primary game genre. We classify tasks by what the developer is asked to do. The 58 extension tasks ask the developer to add or complete functionality, including rebuilding the missing rules in Task~28. The two repair tasks ask the developer to diagnose and fix defects in existing code.

We measure instruction length in tokens using \texttt{o200k\_base} (\texttt{tiktoken} 0.13.0) on each released English \texttt{instruction.md} file, including Markdown and code. The median is 5,003 tokens, with a range of 3,142 to 11,320. The Dims.\ column gives the number of distinct diagnostic dimensions represented in each task. G, B and I denote the numbers of gate, behavior and integration checks.

{\footnotesize
\setlength{\tabcolsep}{3pt}
\renewcommand{\arraystretch}{0.98}
\begin{longtable}{@{}rlllrrrrrr@{}}
\caption{Task characteristics and 1,268 scored checks across 60 tasks.}\label{tab:roster}\\
\toprule
\# & Dataset ID & Genre & Task type & Tokens & Dims. & G & B & I & Total \\
\midrule
\endfirsthead
\toprule
\# & Dataset ID & Genre & Task type & Tokens & Dims. & G & B & I & Total \\
\midrule
\endhead
\midrule
\multicolumn{10}{r}{Continued on next page}\\
\endfoot
\bottomrule
\endlastfoot
1 & \texttt{GD-DEV-100} & Platformer \& runner & Extension & 6,965 & 5 & 3 & 12 & 12 & 27 \\
2 & \texttt{GD-DEV-102} & Simulation & Extension & 5,866 & 4 & 2 & 6 & 15 & 23 \\
3 & \texttt{GD-DEV-103} & Survivor-like & Extension & 4,824 & 4 & 2 & 8 & 7 & 17 \\
4 & \texttt{GD-DEV-104} & Sports \& driving & Extension & 6,144 & 3 & 2 & 11 & 8 & 21 \\
5 & \texttt{GD-DEV-107} & Beat 'em up & Extension & 7,391 & 6 & 1 & 7 & 7 & 15 \\
6 & \texttt{GD-DEV-112} & Platformer \& runner & Extension & 6,715 & 5 & 1 & 6 & 14 & 21 \\
7 & \texttt{GD-DEV-120} & Platformer \& runner & Extension & 6,919 & 5 & 1 & 13 & 5 & 19 \\
8 & \texttt{GD-DEV-121} & Platformer \& runner & Extension & 4,209 & 5 & 1 & 6 & 9 & 16 \\
9 & \texttt{GD-DEV-122} & Simulation & Extension & 5,382 & 5 & 1 & 13 & 6 & 20 \\
10 & \texttt{GD-DEV-125} & Sports \& driving & Extension & 3,981 & 5 & 2 & 12 & 4 & 18 \\
11 & \texttt{GD-DEV-014} & Simulation & Extension & 4,491 & 6 & 1 & 8 & 9 & 18 \\
12 & \texttt{GD-DEV-015} & Platformer \& runner & Extension & 3,470 & 5 & 2 & 13 & 8 & 23 \\
13 & \texttt{GD-DEV-018} & Rhythm & Extension & 5,285 & 5 & 1 & 5 & 13 & 19 \\
14 & \texttt{GD-DEV-019} & Tower defense & Extension & 3,142 & 4 & 1 & 12 & 10 & 23 \\
15 & \texttt{GD-DEV-202} & Simulation & Extension & 8,892 & 5 & 3 & 11 & 10 & 24 \\
16 & \texttt{GD-DEV-205} & Shooter & Extension & 6,914 & 5 & 1 & 8 & 11 & 20 \\
17 & \texttt{GD-DEV-210} & Simulation & Repair & 3,581 & 4 & 3 & 7 & 12 & 22 \\
18 & \texttt{GD-DEV-211} & Survivor-like & Extension & 7,031 & 5 & 2 & 13 & 5 & 20 \\
19 & \texttt{GD-DEV-212} & Rhythm & Extension & 6,754 & 4 & 3 & 11 & 7 & 21 \\
20 & \texttt{GD-DEV-021} & Deckbuilder & Extension & 4,143 & 5 & 2 & 14 & 7 & 23 \\
21 & \texttt{GD-DEV-021B} & Survivor-like & Extension & 3,858 & 6 & 2 & 14 & 8 & 24 \\
22 & \texttt{GD-DEV-022} & Platformer \& runner & Repair & 6,904 & 5 & 2 & 18 & 12 & 32 \\
23 & \texttt{GD-DEV-029} & Tower defense & Extension & 4,410 & 6 & 3 & 21 & 4 & 28 \\
24 & \texttt{GD-DEV-030} & Puzzle & Extension & 4,269 & 5 & 1 & 13 & 4 & 18 \\
25 & \texttt{GD-DEV-031} & Shooter & Extension & 5,862 & 3 & 1 & 9 & 4 & 14 \\
26 & \texttt{GD-DEV-032} & Puzzle & Extension & 5,437 & 6 & 1 & 20 & 1 & 22 \\
27 & \texttt{GD-DEV-033} & Platformer \& runner & Extension & 3,530 & 4 & 2 & 10 & 5 & 17 \\
28 & \texttt{GD-DEV-043} & Platformer \& runner & Extension & 11,320 & 6 & 1 & 19 & 19 & 39 \\
29 & \texttt{GD-DEV-045} & Puzzle & Extension & 3,188 & 5 & 3 & 14 & 10 & 27 \\
30 & \texttt{GD-DEV-046} & Rhythm & Extension & 5,036 & 5 & 2 & 13 & 11 & 26 \\
31 & \texttt{GD-DEV-048} & Platformer \& runner & Extension & 5,396 & 6 & 1 & 9 & 9 & 19 \\
32 & \texttt{GD-DEV-051} & Tower defense & Extension & 4,049 & 6 & 1 & 10 & 7 & 18 \\
33 & \texttt{GD-DEV-053} & Platformer \& runner & Extension & 9,088 & 5 & 1 & 10 & 15 & 26 \\
34 & \texttt{GD-DEV-054} & Shooter & Extension & 4,388 & 5 & 1 & 6 & 8 & 15 \\
35 & \texttt{GD-DEV-056} & Shooter & Extension & 6,138 & 6 & 1 & 9 & 13 & 23 \\
36 & \texttt{GD-DEV-057} & Sports \& driving & Extension & 7,168 & 4 & 1 & 4 & 7 & 12 \\
37 & \texttt{GD-DEV-058} & Tower defense & Extension & 6,883 & 5 & 2 & 8 & 7 & 17 \\
38 & \texttt{GD-DEV-059} & Rhythm & Extension & 3,425 & 5 & 2 & 7 & 8 & 17 \\
39 & \texttt{GD-DEV-060} & Puzzle & Extension & 4,525 & 6 & 1 & 10 & 7 & 18 \\
40 & \texttt{GD-DEV-061} & Platformer \& runner & Extension & 4,349 & 6 & 3 & 8 & 15 & 26 \\
41 & \texttt{GD-DEV-063} & Shooter & Extension & 7,529 & 6 & 2 & 8 & 7 & 17 \\
42 & \texttt{GD-DEV-064} & Sports \& driving & Extension & 3,975 & 5 & 1 & 11 & 3 & 15 \\
43 & \texttt{GD-DEV-066} & Puzzle & Extension & 4,542 & 4 & 1 & 4 & 10 & 15 \\
44 & \texttt{GD-DEV-067} & Platformer \& runner & Extension & 4,851 & 5 & 1 & 8 & 11 & 20 \\
45 & \texttt{GD-DEV-068} & Platformer \& runner & Extension & 8,175 & 6 & 1 & 10 & 5 & 16 \\
46 & \texttt{GD-DEV-070} & Shooter & Extension & 4,634 & 6 & 2 & 11 & 7 & 20 \\
47 & \texttt{GD-DEV-073} & Platformer \& runner & Extension & 7,363 & 5 & 2 & 13 & 12 & 27 \\
48 & \texttt{GD-DEV-074} & Sports \& driving & Extension & 3,244 & 5 & 1 & 11 & 8 & 20 \\
49 & \texttt{GD-DEV-076} & Simulation & Extension & 3,149 & 6 & 2 & 15 & 4 & 21 \\
50 & \texttt{GD-DEV-080} & Puzzle & Extension & 4,414 & 4 & 2 & 10 & 9 & 21 \\
51 & \texttt{GD-DEV-082} & Puzzle & Extension & 3,648 & 5 & 2 & 11 & 10 & 23 \\
52 & \texttt{GD-DEV-084} & Platformer \& runner & Extension & 5,742 & 6 & 3 & 8 & 14 & 25 \\
53 & \texttt{GD-DEV-086} & Platformer \& runner & Extension & 4,952 & 4 & 2 & 12 & 5 & 19 \\
54 & \texttt{GD-DEV-087} & Platformer \& runner & Extension & 3,427 & 5 & 1 & 4 & 8 & 13 \\
55 & \texttt{GD-DEV-088} & Deckbuilder & Extension & 8,478 & 6 & 1 & 8 & 11 & 20 \\
56 & \texttt{GD-DEV-093} & Tower defense & Extension & 4,970 & 4 & 1 & 7 & 12 & 20 \\
57 & \texttt{GD-DEV-094} & Tower defense & Extension & 7,085 & 5 & 1 & 10 & 16 & 27 \\
58 & \texttt{GD-DEV-099} & Platformer \& runner & Extension & 4,389 & 6 & 1 & 7 & 6 & 14 \\
59 & \texttt{GD-DEV-L100} & Puzzle & Extension & 9,937 & 6 & 4 & 34 & 13 & 51 \\
60 & \texttt{GD-DEV-L500} & Sports \& driving & Extension & 9,101 & 5 & 2 & 12 & 2 & 16 \\
\midrule
 & Total &  &  & 334,927 &  & 100 & 642 & 526 & 1,268 \\
\end{longtable}
}

\section{Comparison with Related Evaluation Protocols}
\label{app:relatedprotocols}

Table~\ref{tab:relatedprotocols} separates the artifact under evaluation from the evidence and unit of judgment. Runtime interaction, regression testing, state access, and diagnostic decomposition occur in prior work; none is an exclusive property of GRACE-Bench. Our analysis combines fixed within-task layer labels with prerequisite-conditioned integration outcomes and raw measurement validity. The comparison describes published protocols, not an experiment running competing evaluators on the same submissions.

\begin{table}[ht]
\centering
\footnotesize
\caption{Protocol comparison with close neighbors. Entries describe reported methods, not exhaustive capabilities or a shared performance ranking.}
\label{tab:relatedprotocols}
\begin{tabularx}{\linewidth}{@{}>{\raggedright\arraybackslash}p{0.20\linewidth}>{\raggedright\arraybackslash}p{0.25\linewidth}>{\raggedright\arraybackslash}X@{}}
\toprule
Work & Evaluated artifact & Grading evidence and diagnostic unit \\
\midrule
FeatureBench\newline\cite{featurebench} & Incremental feature development and from-scratch reconstruction. & Fail-to-Pass and Pass-to-Pass tests, with resolved and partial-correctness metrics. \\
\addlinespace
GameDevBench\newline\cite{gamedevbench} & Tutorial-derived Godot project tasks. & Deterministic tests, including runtime interactions; verified references and human task review. \\
\addlinespace
GameCraft-Bench\newline\cite{gamecraftbench} & Complete Godot projects. & Build gate, replay of submitted interaction traces, and multimodal rubric scores for mechanics, content, functional visuals, and presentation. \\
\addlinespace
WebGameBench\newline\cite{webgamebench} & Deployed browser games from structured specifications. & Browser-agent pass/fail/unverified evidence supports delivery labels; evaluator/infrastructure-invalid records are excluded from delivery-rate denominators. \\
\addlinespace
GameXpert-Bench\newline\cite{gamexpertbench} & Generation, web-game repair, and multi-turn optimization tracks. & GameFix: deterministic bug-site F2P/P2P checks. GameGen: implementation/runtime diagnostics. GameOpt: requirement, integration/edge-case, and regression items. \\
\addlinespace
WorldCoder-Bench\newline\cite{worldcoderbench} & Generated Three.js worlds. & Hidden, mutation-hardened runtime contracts; affordance/state/transition coverage and the fraction of hidden assertions passing (V-Cov). \\
\addlinespace
GameGen-Verifier\newline\cite{gamegenverifier} & Verification of generated web-stack games. & Injected states, bounded actions, and mixed VLM/assertion verdicts; specification-level failure propagation. Failed state setup can also yield a fail verdict. \\
\addlinespace
GRACE-Bench & Extension and repair of existing Godot 2D projects. & Fixed executable checks with gate/behavior/integration labels and seven diagnostic dimensions; conditional integration outcomes retain valid pass, measured failure, and unresolved status. \\
\bottomrule
\end{tabularx}
\end{table}

\paragraph{Engine execution does not determine the oracle.}
AutoUE~\cite{autoue} generates Unreal Engine games and collects executed interactions, screenshots, and logs for model-based evaluation. In contrast, JamBench, introduced in JAMER~\cite{jamer}, uses offline LLM-generated configuration followed by rule-driven input and structural/runtime-behavior scoring without LLM verdicts. Its behavior score compares activity with reference statistics rather than proving every specified gameplay rule. These protocols illustrate why engine choice, runtime evidence, and final decision rule must be described separately. GRACE-Bench's optional image feedback belongs to the solving interface; it does not replace its executable grading checks with a visual judge.

\paragraph{Scope of the comparison.}
A delivery label, repaired bug site, rubric score, and passed assertion are different units. Tasks, interfaces, budgets, and aggregation also differ, so external scores cannot establish relative difficulty.

\end{document}